%% file: arxiv.tex
\ifdefined\singlecolumnpreprint
  \PassOptionsToClass{11pt}{article}
\else
  \def\twocolumnpreprint{1}
  \RequirePackage{fix-cm}
  \PassOptionsToClass{twocolumn,10pt}{article}
\fi
\documentclass[letterpaper]{article}
\ifdefined\singlecolumnpreprint\else
  \PassOptionsToPackage{hyphens}{url}
  \usepackage{usenix2019_v3}
\fi
\def\publicationversion{1}

\usepackage{graphicx}
\usepackage{tikz}
\usetikzlibrary{arrows.meta}
\usepackage{booktabs,multirow,array}
\usepackage{amsmath,amssymb}
\usepackage[normalem]{ulem}
\usepackage{listings,tcolorbox}
\tcbuselibrary{listings}
\usepackage{labpreprint}
\input{macros}

\newcommand{\vtTitleName}{VeriTile:}
\newcommand{\vtRunningName}{VeriTile:}
\input{arxiv/accent}

\title{\vtTitleName{} Machine-Checked Verification\\%
of Triton Kernels with LLM Agents}
\input{arxiv/authors}
\runningtitle{\vtRunningName{} Verifying Triton Kernels in Lean}
\runningauthor{Li, Yang, He, Li, Gupta, and Yang}
\hypersetup{pdfsubject={Machine-checked verification of Triton GPU kernels in Lean}}
\ifdefined\singlecolumnpreprint
  \renewcommand{\proofcodefont}{\fontencoding{T1}\ttfamily\fontsize{9.2}{10.6}\selectfont}
\fi

\begin{document}
\ifdefined\singlecolumnpreprint
  \maketitle
  \begin{abstract}
    \input{sections/00-abstract}
  \end{abstract}
\else
  \twocolumn[{\linespread{1.05}\selectfont%
  \maketitle
  \begin{abstract}
    \input{sections/00-abstract}
  \end{abstract}
  \vskip 16pt}]
\fi
\input{paper-body}

\referencepage
\bibliographystyle{unsrt}
\bibliography{references}
\end{document}

%% file: macros.tex
\newif\ifanonymous
\anonymoustrue
\ifdefined\publicationversion\anonymousfalse\fi
\ifanonymous
  \newcommand{\systemname}{VeriTriton}
  \newcommand{\agentname}{TritonProver}
  \newcommand{\benchname}{VeriTritonBench}
\else
  \newcommand{\systemname}{VeriTile}
  \newcommand{\agentname}{TileProver}
  \newcommand{\benchname}{VeriTileBench}
\fi
\newcommand{\subsetKernels}{VTB-Kernels}
\newcommand{\subsetBugs}{VTB-Issues}
\newcommand{\subsetPretrain}{VTB-Pretrain}

\graphicspath{{figures/}}

\newcommand{\backmattersection}[1]{%
  \section*{#1}%
  \ifdefined\publicationversion\addcontentsline{toc}{section}{#1}\fi}

\newcommand{\tablecaptionspace}{\par}

\newenvironment{paperitemize}{%
  \begin{list}{\labelitemi}{%
    \setlength{\leftmargin}{1em}%
    \setlength{\labelwidth}{0.5em}%
    \setlength{\labelsep}{0.5em}%
    \setlength{\itemindent}{0pt}%
    \setlength{\topsep}{0pt}%
    \setlength{\partopsep}{0pt}%
    \setlength{\itemsep}{0pt}%
    \setlength{\parsep}{0pt}%
  }%
}{\end{list}}

\newcommand{\code}[1]{\texttt{#1}}
\newcommand{\proofcodefont}{\fontencoding{T1}\ttfamily\fontsize{8.2}{9.4}\selectfont}
\definecolor{vtcodebackground}{RGB}{248,250,252}
\definecolor{vtcodeheader}{RGB}{237,242,247}
\definecolor{vtcodeborder}{RGB}{199,210,222}
\definecolor{vtcodeaccent}{RGB}{43,78,119}
\definecolor{vtcodeintrinsic}{RGB}{30,104,108}
\definecolor{vtcodecomment}{RGB}{89,103,121}
\lstdefinestyle{proofcolors}{
  framerule=0.4pt,
  rulecolor=\color{black!35},
  backgroundcolor=\color{black!2},
  keywordstyle=\bfseries\color{black}
}
\lstdefinestyle{tritonkernel}{
  language=Python,
  basicstyle=\ttfamily\fontsize{8.2}{9.4}\selectfont,
  keywordstyle=\bfseries\color{vtcodeaccent},
  morekeywords=[2]{tl,load,to,float32},
  keywordstyle=[2]\color{vtcodeintrinsic},
  commentstyle=\color{vtcodecomment},
  stringstyle=\color{vtcodeaccent},
  frame=none,
  aboveskip=0pt,
  belowskip=0pt,
  columns=fixed,
  basewidth=0.5em,
  keepspaces=true,
  breaklines=true,
  breakatwhitespace=true,
  showstringspaces=false,
  tabsize=4,
  numbers=none
}
\lstdefinestyle{leankernel}{
  style=tritonkernel,
  basicstyle=\fontencoding{T1}\ttfamily\fontsize{8.2}{9.4}\selectfont,
  morekeywords={where,in,with_triton_call,call_args,triton,noncomputable},
  morekeywords=[2]{program_id,full,uint64,sqrt,arange,store,bfloat16,fp32,bf16},
  morecomment=[l]{--},
  literate={x_i}{{$x_i$}}2
           {δ_i}{{$\delta_i$}}2
           {γ}{{$\gamma$}}1
           {β}{{$\beta$}}1
           {ε}{{$\varepsilon$}}1
           {μ}{{$\mu$}}1
           {δ}{{$\delta$}}1
           {ŷ}{{$\hat y$}}1
           {σ}{{$\sigma$}}1
           {ℝ}{{$\mathbb{R}$}}1
           {∑}{{$\sum$}}2
           {→}{{$\to$}}2
           {≡}{{$\equiv$}}1
           {⊨}{{$\models$}}1
           {≤}{{$\leq$}}1
}
\newtcblisting{kernelcode}[1][]{
  listing only,
  listing options={style=leankernel},
  colback=vtcodebackground,
  colbacktitle=vtcodeheader,
  colframe=vtcodeborder,
  coltitle=vtcodeaccent,
  title={LayerNorm candidate\hfill\normalfont\sffamily\scriptsize Lean + Triton-style DSL},
  fonttitle=\sffamily\bfseries\scriptsize,
  boxrule=0.4pt,
  boxsep=0pt,
  arc=2pt,
  left=7pt,
  right=7pt,
  top=4pt,
  bottom=4pt,
  toptitle=3pt,
  bottomtitle=3pt,
  before skip=0pt,
  after skip=0pt,
  #1
}

\NewDocumentCommand{\mike} { mO{} }{\textcolor{blue}{\textsuperscript{\textit{Mike}}\textsf{\textbf{\small[#1]}}}}

%% file: arxiv/accent.tex
\colorlet{PaperAccent}{vtcodeaccent}
\colorlet{PaperLink}{PaperAccent}
\colorlet{PaperNumber}{PaperAccent}
\colorlet{PaperLine}{PaperAccent!34}
\ifdefined\twocolumnpreprint
  \lstdefinestyle{proofcolors}{
    framerule=.8pt,
    rulecolor=\color{PaperAccent!55},
    backgroundcolor=\color{vtcodebackground},
    keywordstyle=\bfseries\color{PaperAccent}
  }
\fi

\newcommand{\vtMark}{%
  \begin{tikzpicture}[x=6.1pt,y=6.1pt,baseline=.8pt]
    \foreach \i/\j/\tone in {0/0/100,1/0/91,2/0/80,0/1/90,1/1/100,2/1/92,0/2/72,1/2/88,2/2/100}
      \fill[PaperAccent!\tone,rounded corners=.6pt] (\i,\j) rectangle ++(.91,.91);
    \draw[white,line width=2.15pt,line cap=round,line join=round]
      (.53,1.46) -- (1.23,.75) -- (2.48,2.27);
  \end{tikzpicture}}
\renewcommand{\vtTitleName}{%
  \texorpdfstring{\smash{\vtMark}\kern.22em\textcolor{PaperAccent}{VeriTile:}}{VeriTile:}}
\renewcommand{\vtRunningName}{\textcolor{PaperAccent}{\textbf{VeriTile:}}}
\newcommand{\vtHairline}{\textcolor{PaperLine}{\rule[.27em]{.16\linewidth}{.46pt}}}
\renewcommand{\abstractname}{%
  \vtHairline\quad\textcolor{PaperAccent}{Abstract}\quad\vtHairline}

%% file: arxiv/authors.tex
\author{Zenan Li\affilmark{1}, Ziran Yang\affilmark{2},
  Mike He\affilmark{2}, Zhaoyu Li\affilmark{3},
  Aarti Gupta\affilmark{2}, Kaiyu Yang\affilmark{2}}
\affiliations{\affilmark{1}ETH Zurich\qquad
  \affilmark{2}Princeton University\qquad
  \affilmark{3}University of Toronto}

%% file: sections/00-abstract.tex
GPU kernels implement the core computations of machine learning, and a
buggy kernel can silently corrupt training and inference.
Testing checks a kernel on only a few inputs, whereas formal verification
can prove it correct for all valid inputs.
However, verifying real-world kernels is challenging: it requires a
faithful formal model of the kernel, a way to handle floating-point
arithmetic, and substantial manual proof effort.
This paper introduces \emph{\systemname{}}, a framework for verifying
kernels written in Triton, a popular Python-based GPU programming language,
using the Lean proof assistant.
To obtain a faithful model, it embeds Triton in Lean with a formal
semantics, so developers can copy a kernel into Lean almost line by line and
state its properties as theorems, e.g., correctness against a mathematical
specification or equivalence to a reference kernel.
To handle floating-point arithmetic, it proves equivalence modulo rewrite
rules, where each rule is either proved in Lean or validated by statistical
tests and kept as an explicit assumption.
To reduce proof effort, we introduce \emph{\agentname{}}, which equips LLM
agents with reusable lemmas and specialized tactics for generating proofs
that Lean checks.
To evaluate \systemname{}, we also construct \emph{\benchname{}}, a benchmark
of 518 verification tasks from TritonBench-G, PyTorch and Triton issues, and
pretraining workloads.
On \benchname{}, \systemname{} formalizes 417 tasks, proves 176 of 177 real-arithmetic correctness goals, and settles 391 of 417 floating-point
equivalence goals.
The lemma library and tactics improve proof success rates for every LLM
and agent harness that we evaluate.
\systemname{} is a step toward a future in which every GPU kernel, whether
written by humans, compilers, or LLMs, comes with a machine-checked
guarantee.

%% file: paper-body.tex
\input{sections/01-introduction}
\input{sections/02-background}
\input{sections/03-triton-in-lean}
\input{sections/04-floating-point}
\input{sections/05-tileprover}
\input{sections/06-evaluation}
\input{sections/07-related-work}
\input{sections/08-future-work}
\input{sections/09-conclusion}
\input{sections/11-flash-attention-example}
\input{sections/10-ai-assisted-development}

%% file: sections/01-introduction.tex
\section{Introduction}
\label{sec:introduction}

Every training step and inference request of a modern machine learning model runs through
GPU kernels: small, highly optimized programs that implement operations such as matrix multiplication, normalization, and attention~\cite{milakov2018online,dao2022flashattention}.
Beyond CUDA, kernels are increasingly written in tile-based languages such
as Triton~\cite{tillet2019triton} and TileLang~\cite{wang2025tilelang}.
These languages are embedded in Python and let developers program at the
level of \emph{tiles}, i.e., blocks of data processed together, while the
compiler maps each tile to threads and memory.
Triton is particularly widespread: PyTorch's compiler,
TorchInductor~\cite{ansel2024pytorch2}, automatically generates Triton
kernels for GPUs.
To make kernels fast, both developers and compilers transform them
aggressively: they fuse operations, restructure reductions, and lower
numerical precision.
These transformations are error-prone, and the resulting bugs are often
silent: a buggy kernel returns plausible but incorrect numbers instead of crashing.
For example, TorchInductor was found to generate a reduction kernel
with an incorrect batch stride, so every batch except the first silently
read the wrong data~\cite{pytorch179931}.

Testing is the standard defense, but it checks a kernel only on a few shapes, strides, and input values. 
Floating-point rounding can also blur a real bug into seemingly acceptable noise.
Formal verification offers a much stronger guarantee: a proof that the
kernel behaves correctly for \emph{all} valid inputs.
Proof assistants such as Lean~\cite{demoura2021lean4} make such proofs
machine-checkable.
In Lean, one writes the kernel's specification and its proof as code, and
Lean checks every step of the proof, so the guarantee does not depend on
trusting whoever wrote the proof, whether a human or an LLM agent~\cite{yang2024formalreasoning}.

However, verifying real-world kernels faces three challenges.
First, to verify a Triton kernel in Lean, we must faithfully formalize its
behavior in Lean.
Real kernels combine pointer arithmetic, masked memory accesses, tiled
loops, and mixed precision, making this translation error-prone for both
humans and LLMs.
Second, floating-point arithmetic is difficult to reason about.
Proofs over real numbers ignore rounding, so they miss bugs such as a
softmax that skips subtracting the row maximum: it is correct over the
reals but can overflow in low-precision arithmetic, such as FP16 or BF16.
Yet requiring exact floating-point equality is too strict.
Floating-point addition is not associative, so an optimization that
reorders a sum, e.g., by splitting it into tiles, changes the
output slightly.
The optimized kernel then cannot be proved equivalent to its reference,
even though the difference is harmless rounding noise.
Third, kernel proofs are laborious.
They interleave arithmetic with loops, index calculations, and memory
accesses; in our experience, the proof for a single kernel ranges from about
a hundred to over ten thousand lines of Lean.

We address these challenges with \emph{\systemname{}}, a framework for
verifying Triton kernels in Lean (Figure~\ref{fig:overview}).
It has three components, one for each challenge.

\input{figures/overview}

\paragraph{Triton in Lean.}
\systemname{} embeds a Triton-style domain-specific language (DSL) in Lean.
Developers copy the body of a Triton kernel into Lean almost line by line,
and \systemname{} translates it mechanically, without using LLMs, into a
typed Lean program with a formal semantics.
The DSL covers the Triton features common in practice, including masked
loads and stores, block pointers, reductions, matrix products, loops, and
casts between precisions.
The semantics defines how each statement reads and updates registers and
memory, and it keeps the precision of every value.
On top of it, developers can state any property of a kernel as a Lean
theorem.
Two common properties are \emph{correctness}, i.e., the kernel computes a
given mathematical function, and \emph{equivalence}, i.e., the kernel
produces the same outputs as a reference kernel.
\systemname{} also proves that the kernel accesses only valid memory and
leaves memory outside its outputs unchanged.

\paragraph{Floating-point reasoning.}
To compare kernels under floating-point arithmetic, \systemname{} proves
\emph{equivalence modulo rewrite rules}: one kernel's output expressions
can be rewritten into the other's, while every floating-point operation,
precision, and cast stays explicit.
Some rules, such as the commutativity of floating-point addition, hold
exactly, and we prove them in Lean against a software model of IEEE-754
arithmetic~\cite{ieee7542019}.
Others, such as reassociation, hold only approximately.
For these rules, \systemname{} runs statistical tests on GPUs to check that
the rewrite neither introduces a systematic bias nor amplifies rounding
error.
Rules that pass become explicit assumptions of the final theorem.
We admit assumptions only for local rewrites of small scalar expressions;
properties of loops, reductions, and memory accesses must still be proved
in Lean.
Conversely, when two kernels are not equivalent, \systemname{} can prove
that no rewriting exists by constructing a counterexample: an
interpretation of floating-point operations that satisfies all the specified rewrite rules
but under which the two kernels produce different outputs.

\paragraph{Proof generation with LLM agents.}
Even with kernels faithfully represented in Lean, writing these proofs by
hand does not scale.
We therefore develop \emph{\agentname{}}, a toolkit that turns
general-purpose LLM coding agents, such as Codex and Claude Code, into
provers for kernel theorems.
\agentname{} provides a library of reusable lemmas about arithmetic, loops,
and memory; specialized tactics for decomposing equivalence goals and
discharging floating-point side conditions; and tools for interacting with
Lean.
The agent writes a proof and revises it based on Lean's feedback until Lean
accepts it.
A separate checker built upon Lean Comparator~\cite{leancomparator} then
ensures that the proof establishes the original
theorem without unsound shortcuts, such as \code{sorry} or extra axioms.

\paragraph{Benchmark and results.}
To evaluate \systemname{}, we construct \emph{\benchname{} (VTB)}, a benchmark of
518 verification tasks in three subsets.
\subsetKernels{} contains 184 kernels from
TritonBench-G~\cite{li2025tritonbench}.
\subsetBugs{} collects 65 kernel pairs from PyTorch and Triton issues: 35 benign pairs are expected to be equivalent, while 30 buggy pairs
are expected to differ.
\subsetPretrain{} contains 269 pairs of reference and optimized kernels from
pretraining workloads.
\systemname{} precisely formalizes 417 tasks, as validated by source checks and
differential testing against the original kernels.
With GPT-6 Astra and an eight-hour budget per theorem, \agentname{} proves 176
of 177 kernels correct over real arithmetic.
Under floating-point arithmetic, it proves 364 equivalences and refutes all
27 formalized buggy pairs, settling 391 of 417 goals.
Additionally, the lemma library and tactics help consistently: removing them lowers the
proof success rate of all four combinations of LLMs and agent harnesses
that we evaluate, on every subset.

In summary, we make the following four contributions:
\begin{paperitemize}
  \item We embed Triton in Lean with a formal semantics, allowing developers
    to faithfully represent kernels in Lean by copying their code almost
    line by line.
  \item We present equivalence modulo rewrite rules for floating-point reasoning that preserves precision and casts and admits approximate rewrites as tested, explicit assumptions.
  \item We develop \agentname{}, which enables LLM agents to generate
    machine-checked proofs for complex kernels, including the forward pass
    of FlashAttention~\cite{dao2022flashattention}.
  \item We construct \benchname{}, a new benchmark, and use it to show that \systemname{}
    formalizes 81\% of its tasks and settles 94\% of the resulting
    floating-point goals.
\end{paperitemize}

As LLMs increasingly write GPU kernels~\cite{ouyang2025kernelbench},
\systemname{} points to a future in which every generated kernel is either
proved equivalent to a trusted reference or refuted with a counterexample.
\ifanonymous
We will release \systemname{} and \benchname{} as open source.
\else
\systemname{} is open source and available at
\mbox{\url{https://github.com/VeriInfra-Lab/VeriTile}}.
\fi

%% file: figures/overview.tex
\begin{figure*}[!t]
  \centering
  \ifanonymous
    \includegraphics[width=\textwidth]{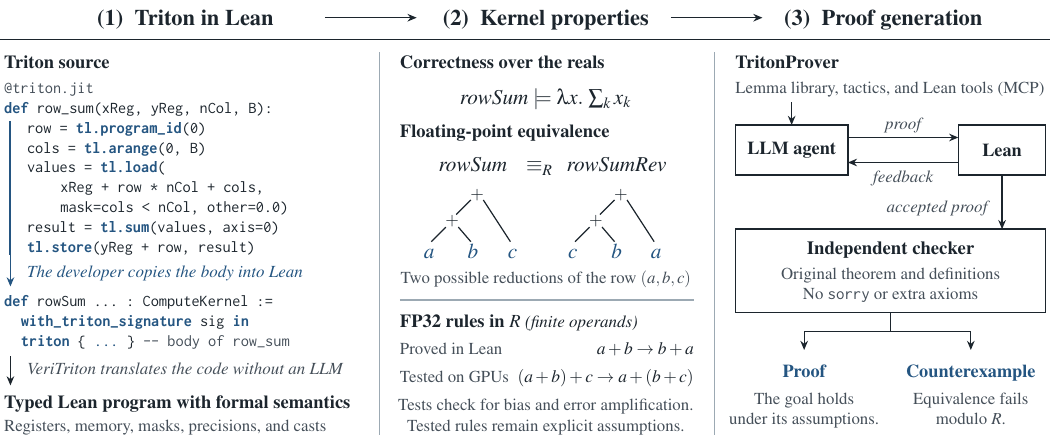}
  \else
    \includegraphics[width=\textwidth]{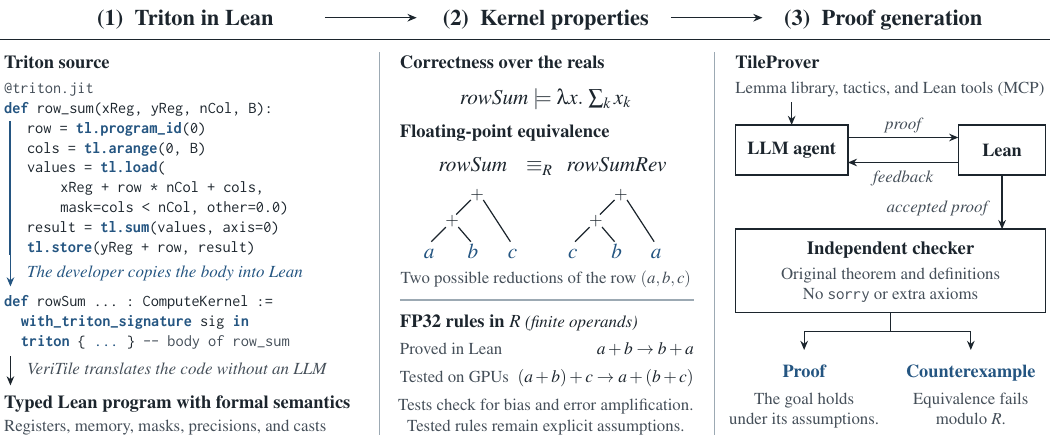}
  \fi
  \caption{Overview of \systemname{}, illustrated with a kernel that sums each
  row of a matrix and a variant (\textit{rowSumRev}) that loads the row in
  reverse order, which changes the order of floating-point additions.
  \textbf{(1)}~The developer copies the body of the Triton kernel into Lean,
  and \systemname{} translates it mechanically into a Lean program with a
  formal semantics.
  \textbf{(2)}~The developer states properties of the kernel as Lean
  theorems, e.g., correctness against a mathematical function or equivalence
  to another kernel modulo floating-point rewrite rules~$R$
  (Section~\ref{sec:fp-equiv}).
  Each rule is either proved in Lean or tested on GPUs and kept as an
  explicit assumption.
  \textbf{(3)}~\agentname{} lets an LLM agent construct the proof using a
  lemma library, specialized tactics, and feedback from Lean, and an
  independent checker validates the result.
  If two kernels are not equivalent, \systemname{} can instead refute
  equivalence with a counterexample.}
  \label{fig:overview}
\end{figure*}

%% file: sections/02-background.tex
\section{Background}
\label{sec:background}

\paragraph{Triton.}
Consider the Triton kernel \code{row\_sum} in Figure~\ref{fig:overview},
which sums each row of a matrix.
It is a Python function launched over a grid of \emph{program instances},
one per row.
Each instance obtains its row index from \code{tl.program\_id(0)} and
computes on \emph{tiles}, i.e., blocks of elements:
\code{tl.arange(0, B)} creates the tile of column indices, and adding it to
the row's starting address gives a tile of addresses, from
which \code{tl.load} reads the row's elements, masking out indices beyond
the row length.
\code{tl.sum} then reduces the tile to a scalar, which \code{tl.store}
writes to the output.
Values have data types such as FP32 and BF16~\cite{wang2019bfloat16},
and \code{.to} converts between them.
The Triton compiler~\cite{tillet2019triton} maps each program instance to
GPU threads for parallel execution.

\paragraph{Lean.}
Lean~\cite{demoura2021lean4} is an increasingly popular proof assistant that
checks formal proofs against precisely stated theorems.
Proofs are usually written with \emph{tactics}, such as \code{simp} and
\code{induction}, and Lean reports the remaining goals or errors after each
step.
Mathlib~\cite{mathlib2020} provides the real numbers, finite sums, and other
mathematics used in our specifications.
Lean can also skip a proof with the \code{sorry} placeholder or assume a
statement with an \code{axiom}.
A trustworthy proof contains no \code{sorry} and relies only on Lean's
standard axioms and the theorem's explicit assumptions.

\paragraph{Running example: LayerNorm.}
\label{sec:layernorm-example}
LayerNorm~\cite{ba2016layernorm} takes an input matrix, normalizes each of
its rows using the row's mean and variance, and then applies an elementwise
scale and bias.
Let $x\in\mathbb{R}^N$ be an input row with $N>0$, and let
$\gamma,\beta\in\mathbb{R}^N$ be the scale and bias vectors.
The output $\hat y\in\mathbb{R}^N$ is
\begin{equation}
\label{eq:layernorm}
\begin{aligned}
&m=\frac{1}{N}\sum_{j=0}^{N-1}x_j,\qquad
v=\frac{1}{N}\sum_{j=0}^{N-1}(x_j-m)^2,\\
&\hat y_i=\frac{x_i-m}{\sqrt{v+\varepsilon}}\,\gamma_i+\beta_i,
\qquad 0\leq i<N,
\end{aligned}
\end{equation}
where $m$ is the mean, $v$ is the variance, and $\varepsilon>0$ is a small
constant that keeps the denominator nonzero.

Figure~\ref{fig:layernorm-comparison} shows two Triton kernels for
LayerNorm, in which each program instance normalizes one row.
Both compute in FP32 and convert the outputs to BF16 before storing them.
The two-pass kernel (Figure~\ref{fig:layernorm-comparison}a) follows
Equation~\ref{eq:layernorm} directly: it loads the row as a tile and
computes the mean and the variance with two reductions.
The Welford kernel (Figure~\ref{fig:layernorm-comparison}b) instead uses
Welford's algorithm~\cite{welford1962variance}, which computes the mean and variance together
in a single pass over the row and is therefore useful when the
row does not fit in one tile.
Starting from $m_0=S_0=0$, iteration $i$ loads $x_i$ and updates the
running mean $m_i$ and the running sum of squared deviations $S_i$
(\code{M} and \code{S} in the code):
\begin{equation}
\label{eq:welford}
\begin{aligned}
& d_i = x_i-m_i, \qquad m_{i+1} = m_i+\frac{d_i}{i+1},\\
& S_{i+1} = S_i+d_i\,(x_i-m_{i+1}).
\end{aligned}
\end{equation}
After the loop, $m=m_N$ and $v=S_N/N$, and the kernel reads the row again to
compute the outputs.

\input{figures/layernorm-comparison}

We want to prove two properties of these kernels.
The first is \emph{correctness}: for every valid row length, input, and
$\varepsilon$, each kernel computes Equation~\ref{eq:layernorm} over the
real numbers, accesses only valid memory, and writes exactly its output
row.
The second is \emph{equivalence}: under floating-point arithmetic, the
Welford kernel computes the same outputs as the two-pass kernel, modulo a
set of rewrite rules.
Neither proof is straightforward.
Proving the Welford kernel correct requires a loop invariant: after each
iteration, \code{M} and \code{S} equal the mean and the sum of squared
deviations of the inputs processed so far.
Proving equivalence must further relate two different sequences of
floating-point operations: \code{tl.sum} adds the inputs in an order chosen
by the compiler, whereas the Welford kernel adds them one at a time and
divides at every step.

%% file: figures/layernorm-comparison.tex
\begin{figure}[t]
\centering
\ifdefined\singlecolumnpreprint
\begin{minipage}[t]{.48\linewidth}
\vspace{0pt}
\else
\begin{minipage}{\columnwidth}
\fi
\begin{kernelcode}[title={(a) Two-pass kernel}]
pid = tl.program_id(0)
offs = pid * rowStride + tl.arange(0, N)
x = tl.load(xReg + offs)
μ = tl.sum(x, axis=0) / count
d = x - μ
v = tl.sum(d * d, axis=0) / count
σ_inv = 1 / tl.sqrt(v + ε)
y = (x - μ) * σ_inv * γ + β
tl.store(yReg + offs, y.to(tl.bfloat16))
\end{kernelcode}
\ifdefined\singlecolumnpreprint
\end{minipage}\hfill
\begin{minipage}[t]{.48\linewidth}
\vspace{0pt}
\else
\par\smallskip
\fi
\begin{kernelcode}[title={(b) Welford kernel}]
pid = tl.program_id(0)
M = 0.0
S = 0.0
for i in range(N):
    xi = tl.load(xReg + (pid * rowStride + i))
    delta = xi - M
    M = M + delta / (i.to(tl.float32) + 1)
    S = S + delta * (xi - M)
v = S / count
σ_inv = 1 / tl.sqrt(v + ε)
offs = pid * rowStride + tl.arange(0, N)
x = tl.load(xReg + offs)
y = (x - M) * σ_inv * γ + β
tl.store(yReg + offs, y.to(tl.bfloat16))
\end{kernelcode}
\end{minipage}
\ifanonymous\vspace{-1em}\fi
\caption{Two Triton kernels for LayerNorm, each normalizing the row selected
by its program ID.
(a)~computes the mean and variance with two reductions
(Equation~\ref{eq:layernorm}).
(b)~computes them in a single loop using Welford's updates
(Equation~\ref{eq:welford}), then reads the row again to normalize it.
\code{count} is $N$ converted to FP32; the loads of $\gamma$ and $\beta$
are omitted.}
\label{fig:layernorm-comparison}
\end{figure}

%% file: sections/03-triton-in-lean.tex
\section{Triton in Lean}
\label{sec:triton-in-lean}

\subsection{Embedding Triton in Lean}
\label{sec:dsl}

\paragraph{Kernel definitions.}
To formalize a Triton kernel in \systemname{}, the user writes a short
\emph{call signature} and copies the body of the kernel's Python function
into a \code{triton \{ ... \}} block in Lean
(Figure~\ref{fig:layernorm-lean}a).
The call signature specifies the kernel's interface:
the storage type of each pointer argument (e.g., FP32 input and BF16
output), runtime scalars such as \code{rowStride}, compile-time constants
such as \code{N}, and the memory regions that the kernel may read and
write.
The copied body preserves the original Python syntax, including indentation,
comments, casts, and statement order.

\paragraph{Mechanical translation.}
A Lean elaborator translates the body into a typed abstract syntax tree
(AST) without any LLM in the loop.
Each AST expression carries its data type (e.g., FP32, BF16, or integer)
and tile shape in its Lean type, allowing Lean's type checker to reject
incompatible operations.
Statements include assignments, stores, loops, and conditionals.
The elaborator rejects unsupported syntax, such as \code{break}.
Some constructs, such as barriers and asynchronous copies, are accepted syntactically
but have no formal semantics defined, so kernels using them cannot be verified;
we leave their semantics to future work.

\paragraph{Checking faithfulness.}
Because the kernel body preserves the original Python syntax, we check
source correspondence by comparing the two bodies structurally.
A script parses both bodies and checks that their calls, operands, casts,
branches, and statement order match, ignoring formatting differences.
We further validate the translation through differential testing~\cite{mckeeman1998differential}: we
interpret the parsed Lean representation and directly execute the original
Triton kernel on the same test inputs and layouts, then compare their outputs.

\paragraph{Supported Triton features.}
Table~\ref{tab:triton-features} summarizes the supported Triton constructs;
operation names omit the \code{tl.} prefix.
The DSL does not support tensor descriptors for the Tensor Memory
Accelerator (TMA), \code{dot\_scaled}, \code{gather}, \code{histogram},
\code{topk}, or \code{reduce} with user-defined combine functions.
Random number generators and atomic operations other than those listed
are also unsupported, as are \code{clamp}, \code{floor}, \code{ceil},
\code{fma}, and \code{fdiv}.

\input{figures/triton-features}

\input{figures/layernorm-lean}

\subsection{Semantics}
\label{sec:semantics}

\paragraph{Execution state and interpreter.}
\systemname{} defines kernel semantics through a deterministic interpreter
written in Lean.
The execution state consists of memory, which maps a region name and an
offset to a typed value; registers, which map variable names to typed
tiles; and the program ID, which identifies the program instance being
executed.
Executing a statement updates the state, and executing a kernel runs its
statements in order, returning the final state or failing, e.g., when an
expression reads an undefined variable.
Masked stores update only positions enabled by the mask, while masked
loads return the specified default value at masked-off positions.
Memory safety is a separate requirement that our theorems prove rather
than assume: every load and store must stay within the bounds of its
declared region.

\paragraph{Arithmetic.}
The interpreter preserves explicit precision and cast information while
supporting different interpretations of arithmetic.
For real-arithmetic correctness, it interprets floating-point values as
exact real numbers, ignoring rounding.
Integers are interpreted as mathematical integers.
For floating-point equivalence, it instead treats each floating-point
operation and cast as an uninterpreted function tagged with its precision.
Rewrite rules specify the relations available for reasoning about these
functions.

\paragraph{Program instances.}
The interpreter executes a single program instance, and theorems quantify
over all program IDs.
For the modeled launch, each instance executes successfully from the same
initial memory, with an explicit write footprint.
When these footprints are pairwise disjoint, the per-instance results can
be merged into one final memory for the grid.

\subsection{Specifying Kernel Properties}
\label{sec:specs}

With kernel execution defined in Lean, users can state properties of its
behavior as Lean theorems.
\systemname{} provides specification templates for two common verification
goals: correctness against a mathematical specification and equivalence to
a reference kernel.

\paragraph{Correctness.}
A correctness theorem $\mathit{io}\models f$ states that a kernel
implements a mathematical function~$f$.
Here, $\mathit{io}$ bundles the kernel with its memory layout: for each
program ID, the regions and offsets from which the kernel reads its inputs
and to which it writes its outputs, as well as any \emph{scratch regions}
that it may use for temporary values.
We override this notation and write $K\models f$ for a kernel $K$ when its layout is clear.
The theorem states that for every program ID and every input satisfying
the theorem's preconditions, execution succeeds, every load and store stays
within the bounds of its declared region, every output cell holds the
value prescribed by $f$, and every memory cell outside the output and
scratch regions is unchanged.

Figure~\ref{fig:layernorm-lean}b shows the correctness theorem for the
Welford kernel, which holds for all strides, all values of $\varepsilon$,
and all row lengths that fit in a 64-bit integer.
In the code, the Welford kernel is named \code{fused}, since it fuses the
computation of both statistics into one loop.
The specification expresses the LayerNorm formula over the reals using
Mathlib~\cite{mathlib2020}.
An automated check prevents circular specifications that define the
expected result by invoking the kernel being verified.

\paragraph{Equivalence.}
An equivalence specification relates a kernel $K$ to a reference kernel $K'$
with the same interface.
Under floating-point arithmetic, the kernels are \emph{equivalent modulo}
a set of rewrite rules $R$, written $K\equiv_R K'$, if
\begin{paperitemize}
  \item for every interpretation of the floating-point operations under
    which all rules in $R$ hold,
  \item for every choice of reduction trees, and
  \item for every input in the specification's domain,
\end{paperitemize}
both kernels, starting from the same memory, execute successfully and
safely, produce the same outputs, and leave memory outside their output
and scratch regions unchanged.
The specification's preconditions restrict the valid inputs and initial
memory layouts.
The rules in $R$ relate computations differing in precision, casts, or
operation order.
Over the reals, equivalence can be established by proving both kernels
correct against the same mathematical specification.
Figure~\ref{fig:layernorm-lean}c shows the floating-point equivalence between
the Welford and two-pass kernels under rules~$R$.

%% file: figures/triton-features.tex
\begin{table}[t]
\centering
\caption{Supported Triton constructs, grouped by category. Semantic
restrictions are described in the text.}
\label{tab:triton-features}
\tablecaptionspace
\vspace{4pt}
\small
\renewcommand{\arraystretch}{1.05}
\setlength{\tabcolsep}{5pt}
\begin{tabular}{@{}>{\raggedright\arraybackslash}p{.23\columnwidth}>{\raggedright\arraybackslash}p{.70\columnwidth}@{}}
\toprule
\textbf{Category} & \textbf{Supported constructs} \\
\midrule
Control flow & \code{for} loops over \code{range} and \code{static\_range};
\code{if}/\code{else}; program IDs and grid sizes. \\
Arithmetic & Arithmetic, comparison, and Boolean operators; bitwise operators
on nonnegative integers; \code{where}, \code{maximum}, \code{minimum},
\code{cdiv}, and \code{div\_rn}. \\
Math functions & \code{exp}, \code{exp2}, \code{log}, \code{log2},
\code{sqrt}, \code{rsqrt}, \code{sigmoid}, \code{tanh}, \code{erf},
trigonometric and hyperbolic functions, and \code{abs}. \\
Tiles & \code{arange}, \code{full}, \code{zeros}, \code{zeros\_like},
broadcasting, \code{reshape}, \code{view}, \code{ravel}, \code{permute},
\code{trans}, \code{flip}, \code{join}, \code{split}, \code{interleave},
and \code{expand\_dims}. \\
Reductions and scans & \code{sum}, \code{max}, \code{min}, \code{argmax},
\code{argmin}, \code{cumsum}, \code{cumprod}, \code{sort}, and
\code{associative\_scan} with built-in combine functions. \\
Matrix\ifdefined\singlecolumnpreprint\space\else\newline\fi products & \code{dot}, with or without an accumulator. \\
Memory & \code{load} and \code{store} through pointer expressions, with masks
and default values; block pointers (\code{make\_block\_ptr}, \code{advance})
with boundary checks; indirect addressing through loaded indices. \\
Data types & FP32, FP16, BF16, FP8, and integer types, with casts and
32-bit bitcasts. \\
Other & \code{rand} and \code{philox}; \code{atomic\_add},
\code{atomic\_xchg}, and \code{atomic\_cas} in the restricted execution model;
compiler hints such as \code{multiple\_of} and \code{max\_contiguous},
which do not affect the semantics. \\
\bottomrule
\end{tabular}
\end{table}

%% file: figures/layernorm-lean.tex
\begin{figure}[t]
\centering
\ifdefined\singlecolumnpreprint
\begin{minipage}[t]{.50\linewidth}
\vspace{0pt}
\else
\begin{minipage}{\columnwidth}
\fi
\begin{kernelcode}[title={(a) Kernel definitions}]
def callSignature : CallSignature where
  pointers := [("xReg",.fp32), ("γReg",.fp32),
               ("βReg",.fp32), ("yReg",.bf16)]
  scalars := [("rowStride",.integer)]
  constexpr := ["N", "ε"]

def twoPassLayerNormKernel ... : ComputeKernel :=
  with_triton_call callSignature
    call_args [rowStride := rowStride] in
  triton { ... }  -- body of Figure 2a, verbatim

def fusedLayerNormKernel
    (xReg γReg βReg yReg : RegionName)
    (N rowStride : Nat) (ε : ℝ) :
    ComputeKernel :=
  with_triton_call callSignature
    call_args [rowStride := rowStride] in
  triton { ... }  -- body of Figure 2b, verbatim
\end{kernelcode}
\ifdefined\singlecolumnpreprint
\end{minipage}\hfill
\begin{minipage}[t]{.48\linewidth}
\vspace{0pt}
\else
\par\smallskip
\fi
\begin{kernelcode}[title={(b) Correctness over the reals}]
specification fused_layernorm_correct
    (N stride : Nat) (hWord : N < 2^64) (ε : ℝ) :
  Spec.Real (fusedIO N stride ε ⊨ fun xs gs bs i =>
    let μ := (∑ j, xs j) / N
    let v := (∑ j, (xs j - μ) ^ 2) / N
    (xs i - μ) / Real.sqrt (v + ε) * gs i + bs i)
\end{kernelcode}
\par\smallskip
\begin{kernelcode}[title={(c) Floating-point equivalence}]
specification layernorm_equiv (N stride : Nat)
    (hBound : N ≤ 2^24) (ε : ℝ) ... (R : Rules) :
  fused ... N stride ε ... ≡[R] twopass ... N stride ε ...
\end{kernelcode}
\end{minipage}
\ifanonymous\vspace{-1em}\fi
\caption{LayerNorm in Lean (simplified).
(a)~The two-pass and Welford kernels share a call signature declaring the
storage type of each pointer. Their bodies are the Triton code in
Figures~\ref{fig:layernorm-comparison}a and~\ref{fig:layernorm-comparison}b,
respectively; the reference kernel's parameters are elided.
(b)~Correctness: the kernel, described by its input and output layout
\code{fusedIO}, computes Equation~\ref{eq:layernorm} over the reals.
(c)~Equivalence: the Welford and two-pass kernels are equivalent modulo the
floating-point rewrite rules~\code{R} (Section~\ref{sec:fp}).}
\label{fig:layernorm-lean}
\end{figure}

%% file: sections/04-floating-point.tex
\section{Floating-Point Reasoning}
\label{sec:fp}

Optimized kernels differ from their references mostly in how they compute
floating-point values: they reorder additions, fuse operations, and change
where values are converted between precisions.
Real arithmetic ignores these differences, and exact floating-point
equality rejects almost every optimization.
\systemname{} instead proves equivalence modulo rewrite rules, each of
which either holds exactly or holds approximately and has passed
statistical tests.

\subsection{Representing Floating-Point Operations}
\label{sec:fp-equiv}

\paragraph{Abstract operations.}
To reason about floating-point arithmetic, \systemname{} executes kernels
over an arbitrary interpretation of the floating-point operations.
Each operation, such as FP32 addition or conversion from FP32 to BF16, is
represented by an \emph{uninterpreted function} tagged with its precision;
its arithmetic properties are specified only through rewrite rules.
Precisions and casts remain explicit, and rewrite rules justify the
numerical transformations used to relate the two kernels.
Reductions such as \code{tl.sum} need special care, because the compiler
chooses the order in which they add their inputs.
\systemname{} models a reduction as an arbitrary addition tree that uses
each input exactly once, plus any padding zeros, and the theorems hold for
every such tree.

\paragraph{Rewrite rules.}
A rewrite rule relates two small scalar expressions over the same
operands, under guards on those operands.
For example, the following rules are stated for FP32 operations:
\begin{center}
\small
\setlength{\tabcolsep}{4pt}
\begin{tabular}{@{}lll@{}}
\toprule
Rule & Rewrite & Guards \\
\midrule
\textsc{Add-Comm} & $a+b\;\to\;b+a$ & $a,b$ finite \\
\textsc{Add-Assoc} & $(a+b)+c\;\to\;a+(b+c)$ & $a,b,c$ finite \\
\textsc{Div-Rcp} & $a/b\;\to\;a\cdot(1/b)$ & $a,b$ finite, $b\neq0$ \\
\textsc{Count-Succ} & $\mathrm{fp}(i+1)\;\to\;\mathrm{fp}(i)+1$ & $0\le i<2^{24}$ \\
\bottomrule
\end{tabular}
\end{center}
Here, $\mathrm{fp}(i)$ converts the integer $i$ to FP32, and the addition
on the right-hand side of \textsc{Count-Succ} uses FP32 arithmetic.
Rules are local: each involves a fixed number of operands and operations,
independent of the kernel's input size.
Properties of reductions, loops, and memory are never admitted as rules
and must be proved.

\subsection{Establishing Rewrite Rules}
\label{sec:fp-rules}

\subsubsection{Exact Rules}
\label{sec:fp-exact}

Some rules hold exactly for finite operands, such as the commutativity of
floating-point addition and multiplication, $a\cdot1=a$, and the exactness
of converting small integers to FP32.
\systemname{} proves these rules in Lean using a bit-level implementation
of IEEE-754 FP32 arithmetic with round-to-nearest-even.
The implementation defines addition, subtraction,
multiplication, division, integer conversion, maximum, and the special
values of the exponential (e.g., $\exp(-\infty)=0$).
A proof shows that, whenever the guards hold, both sides of the rule
compute the same bits, regardless of how the remaining operations are
interpreted.
For example, \textsc{Count-Succ} proves that converting $i+1$ to FP32
equals converting $i$ and then adding one in FP32, for $0\le i<2^{24}$.
This justifies the counter update used in the Welford proof.

\subsubsection{Tested Rules}
\label{sec:numerical-assumptions}

Many useful rewrites, such as reassociation and replacing division with
multiplication by the reciprocal, hold only approximately.
\systemname{} tests each such rule on GPUs and admits it as an explicit
assumption only if it passes two checks.
Prior work identifies two ways in which rounding differences can affect
training (Figure~\ref{fig:training-effects}).
A persistent \emph{directional bias} can accumulate across updates into
systematic parameter drift~\cite{qiu2026lowprecision,huang2026observability},
and \emph{error fluctuations} can alter optimization even when rounding
errors have zero mean~\cite{ozkara2025stochasticrounding}.
We therefore test whether a rewrite introduces systematic bias or
amplifies the peak rounding error.

\input{figures/training-effects}

For a rule rewriting an expression $P$ into $Q$, let $O$ compute the same
quantity in FP64 as an approximate oracle.
For example, for FP32 reassociation, the input is $z=(a_1,a_2,a_3)$,
$P(z)=(a_1+a_2)+a_3$ and $Q(z)=a_1+(a_2+a_3)$ in FP32, and $O(z)$ is the
FP64 sum.
We draw one batch of $4096\times4096$ independent inputs, with each
operand sampled from a normal distribution with mean and standard deviation
1 and rounded to the input precision.
We compute $P$ and $Q$ with Triton on a GPU in the rule's precision, and
$O$ in FP64.
We discard inputs that violate the rule's guards or produce NaN or
infinity, leaving $n$ inputs $z_1,\ldots,z_n$.

\paragraph{Systematic bias.}
The bias check measures the signed output shift caused by the rewrite for
each input, in units in the last place (ULPs),
\[
b_i=\frac{Q(z_i)-P(z_i)}{u(z_i)},
\]
where $u(z_i)$ is the spacing between adjacent representable values near
$O(z_i)$.
With sample mean $\hat b$ and sample standard deviation $s_b$, the check
passes if
\[
|\hat b|+c_b\,\frac{s_b}{\sqrt n}\;\leq\;\tau_b,
\]
i.e., if a confidence interval for the mean shift lies entirely within the
tolerance range $[-\tau_b,\tau_b]$~\cite{lakens2017equivalence}.
We use $\tau_b=0.05$~ULP and $c_b=5$, which gives an approximately
$99.99994\%$ interval under a Gaussian approximation.

\paragraph{Error amplification.}
Because positive and negative shifts can cancel, a small mean shift does
not rule out large errors.
The amplification check therefore compares the peak absolute errors
of $P$ and $Q$ with respect to the oracle,
\[
e_F^{\max}=\max_{1\le i\le n}|F(z_i)-O(z_i)|,\qquad F\in\{P,Q\},
\]
and passes if $e_Q^{\max}\leq\tau_\rho\,e_P^{\max}$.
Following the numerical tests of
FlashAttention~\cite{flashattention2026numericaltests}, we set
$\tau_\rho=10$, which limits peak-error amplification to one order of
magnitude.

A rule that passes both checks is recorded together with its test
configuration and evidence.

\subsection{Proving and Refuting Equivalence}
\label{sec:fp-proofs}

\paragraph{Proving equivalence.}
\systemname{} proves equivalence by constructing a \emph{derivation}: a
sequence of local rewrites and symbolic execution steps.
Each step either applies a rule in $R$ to a subexpression or follows from
symbolic execution, i.e., executing both kernels on symbolic values, which
is valid for every interpretation.
Lean checks each rule's guards at its application site, using the
specification's preconditions and properties established during the proof.
In Lean, a tested rule's admission is an explicit assumption of every theorem that
uses it.
For each theorem, \systemname{} reports which tested rules its proof
actually uses, separately from the exact rules.

\paragraph{LayerNorm example.}
The LayerNorm equivalence holds for
rows of up to $2^{24}$ elements, under guards requiring the intermediate
values to be finite and the divisors to be nonzero.
Its proof first uses a loop invariant to relate Welford's running
statistics to an auxiliary addition tree over the inputs processed so far,
using exact rules for the loop counter and tested rules for reassociation,
distributivity, and cancellation.
It then relates this tree to the arbitrary tree of \code{tl.sum} in the
two-pass kernel using reassociation and the elimination of padding zeros.
Finally, it carries the statistics through normalization and the BF16
cast, which are identical in both kernels.

For structural fusion, no tested rules may be needed.
For example, a fused SwiGLU kernel is equivalent to its two unfused stages,
including the BF16 cast of the intermediate result, without any tested
rules.

\paragraph{What equivalence guarantees.}
If every rule in $R$ holds exactly under IEEE-754 arithmetic, equivalence
modulo $R$ guarantees identical outputs under that arithmetic.
If $R$ contains approximate rules, such as reassociation, those rules need
not hold exactly under IEEE-754 arithmetic.
When approximate rules are used, the proof establishes equivalence under
those assumptions but does not bound the numerical error of the whole
kernel.
Approximate rules are explicit assumptions about the abstract operations.
Lean checks that kernel equivalence follows from these assumptions.

\paragraph{Refuting equivalence.}
To show that two kernels are \emph{not} equivalent modulo $R$, it
suffices to give an interpretation that satisfies all rules in $R$ and a
valid input on which the kernels' outputs differ.
Since every allowed rewrite preserves equality under that interpretation,
no derivation using $R$ can establish equivalence between the two kernels.
This is how \systemname{} refutes buggy kernels: the counterexample shows
that the difference cannot be explained by the allowed rewrites.

%% file: figures/training-effects.tex
\begin{figure}[t]
  \centering
  \ifdefined\singlecolumnpreprint
  \includegraphics[width=.88\linewidth]{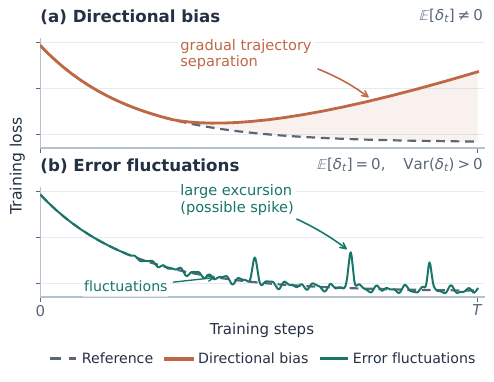}
  \else
  \includegraphics[width=\columnwidth]{figures/training-effects-plot.pdf}
  \vspace{-2em}
  \fi
  \caption{Possible training effects of numerical update perturbations
  $\delta_t$ (schematic curves).
  \textbf{(a)} Persistent directional bias can accumulate into parameter
  drift~\cite{huang2026observability}.
  \textbf{(b)} Fluctuations can affect training even without directional
  bias~\cite{ozkara2025stochasticrounding}.
  The spikes illustrate possible excursions in the loss curve.
  Biased drift can also trigger spikes~\cite{liu2026grokking}.}
  \label{fig:training-effects}
\end{figure}

%% file: sections/05-tileprover.tex
\section{Proof Generation with \agentname{}}
\label{sec:tileprover}

Constructing proofs by hand is laborious: proof code can exceed
implementation code by an order of magnitude~\cite{hawblitzel2014ironclad,klein2009sel4}.
\agentname{} enables general-purpose LLM coding agents to construct these
proofs.
It builds on the observation that kernel proofs share most of their
structure.

\subsection{Structure of Kernel Proofs}
\label{sec:proof-structure}

We illustrate this structure using the correctness proof for the Welford
kernel in our running example.
The proof establishes memory safety and functional correctness: every
load and store stays within its declared region, execution produces the
specified outputs, and memory outside the output and scratch regions
remains unchanged.
The functional-correctness proof decomposes along the kernel's statements:
\begin{paperitemize}
  \item A \emph{loop lemma} proves that the invariant holds initially and is
    preserved by each iteration, establishing the running statistics after
    the loop.
  \item An \emph{arithmetic lemma} shows that Welford's updates compute the
    same mean and variance as the reference two-pass formulation.
  \item A \emph{store lemma} shows that the normalized values are written
    to the intended output cells, which requires the output offsets to be
    distinct.
  \item \emph{Frame lemmas} prove that memory outside the output and scratch
    regions remains unchanged.
\end{paperitemize}
Only the invariant and the arithmetic lemma are specific to Welford's
algorithm; the loop, store, and frame lemmas can be reused across kernels.
Equivalence proofs reuse these execution lemmas and connect the two
kernels through a derivation.

\subsection{Lemma Library and Tactics}
\label{sec:implementation-library}

\paragraph{Lemma library.}
\agentname{}'s lemma library lets agents reuse established results instead
of reconstructing common proof steps for each kernel.
For example, once an agent supplies a loop invariant, it can apply a
general loop lemma to establish the loop's behavior.
Memory lemmas similarly connect stores to subsequent reads and show that
unrelated memory remains unchanged.

The library covers four categories:
(1)~\emph{Loops}: invariant-based reasoning for the loop forms of the DSL;
(2)~\emph{Memory}: reading back stored values, frame properties of stores,
and lemmas showing that distinct indices map to distinct memory offsets,
including affine and row-major layouts;
(3)~\emph{Mathematics}: specifications and identities for common kernels,
e.g., Welford's algorithm, the equivalence of naive and numerically stable
softmax, and blocked matrix products; and
(4)~\emph{Floating point}: floating-point rewrite rules and lemmas about
reduction trees.
These results complement one another: an agent can combine an
algorithm-specific identity, such as Welford's variance identity, with
reusable loop and memory reasoning.

Lemmas are organized into Lean modules by topic.
The agent searches for them by name, type pattern, or a natural-language
description of the desired result.
We construct the library automatically by generalizing reusable
auxiliary lemmas from completed proofs.

\paragraph{Specialized tactics.}
\label{sec:tactics}

\agentname{} provides three tactics for goals that recur in kernel proofs.
\code{split\_equiv} decomposes an equivalence goal between two kernels:
it aligns their statements, proves identical statements equivalent
directly, and leaves one subgoal for each changed fragment, together with
its surrounding context.
\code{solve\_fp} searches for a short sequence of rewrite rules that relates
two floating-point expressions, using at most eight steps by default.
It discharges the rules' guards from the hypotheses and leaves the goal
unchanged if no proof is found.
\code{disprove} refutes an equivalence goal by finding an interpretation
that satisfies the allowed rules and a valid input on which the kernels
produce different outputs.

\subsection{Agent and Tools}
\label{sec:implementation-proofs}

\paragraph{Agent integration.}
\agentname{} supports coding-agent harnesses such as
Codex~\cite{openaicodex}, Claude Code~\cite{anthropicclaudecode}, and
Pi~\cite{picodingharness}.
It exposes Lean tools through the Model Context Protocol
(MCP)~\cite{anthropic2024mcp}.
The agent receives a Lean file containing the theorem statement and a
\code{sorry} placeholder, then constructs and revises the proof using
Lean's feedback.

The agent interacts with Lean through
\code{lean-rs-mcp},
a Rust port of \code{lean-lsp-mcp}~\cite{dressler2025leanlspmcp} that we
extend with additional tools.
Its tools let the agent inspect the goal and hypotheses at any position in
the proof, read diagnostics, compare proof states before and after a
tactic, get explanations of common errors, search for lemmas, and find
examples of how existing proofs use a lemma.
\code{lean-rs-mcp} reuses Lean servers across requests and sets timeouts, so
that a stalled request returns control to the agent.

\paragraph{Checking proofs.}
\label{sec:implementation-checking}

An agent may try to game the verification task, e.g., by weakening the
theorem or by leaving parts of the proof unfinished.
\agentname{} therefore performs its final proof check with an independent
checker built on Lean Comparator~\cite{leancomparator}.
We extend Comparator with a workflow that snapshots the original theorem
and its project before proof generation and checks the agent's completed
proof against this snapshot.
After the agent finishes, the checker verifies that the theorem statement
and every definition it refers to are unchanged, that the proof uses no
\code{sorry} and no axioms beyond Lean's standard ones, and that Lean's
trusted proof checker accepts the proof in a sandbox.
Tested rules enter only through the assumptions of the original theorem,
so the agent cannot introduce new assumptions.

%% file: sections/06-evaluation.tex
\section{Evaluation}
\label{sec:evaluation}

We evaluate \systemname{} on \benchname{} to answer three questions:
\begin{paperitemize}
  \item \textbf{RQ1:} Can \systemname{} faithfully formalize real-world
    Triton kernels in Lean?
  \item \textbf{RQ2:} Can \agentname{} prove correctness and prove or refute
    equivalence of the formalized kernels?
  \item \textbf{RQ3:} How much do the lemma library and specialized tactics
    help different LLM agents?
\end{paperitemize}

\subsection{Experimental Setup}
\label{sec:evaluation-setup}

\paragraph{\benchname{}.}
\benchname{} contains 518 tasks in three subsets.
Each task consists of a kernel or a pair of kernels and has one or two
\emph{goals}, i.e., theorems to prove or refute.
\begin{paperitemize}
  \item \subsetKernels{} contains the 184 kernels of
    TritonBench-G~\cite{li2025tritonbench}.
    Each kernel has two goals: correctness under real arithmetic, and
    floating-point equivalence to an optimized variant generated by
    GPT-6 Astra.
  \item \subsetBugs{} collects 65 pairs of kernels from PyTorch and
    Triton issues: 35 benign pairs expected to be equivalent and 30 buggy
    pairs.
    The goal is to prove equivalence for benign pairs and refute it for
    buggy pairs.
  \item \subsetPretrain{} contains 269 kernel equivalence tasks, each
    consisting of a pair of reference and optimized kernels derived from
    pretraining workloads, including RMSNorm and fused kernels
    for SwiGLU, rotary embeddings, cross-entropy, and Muon optimizer updates.
\end{paperitemize}
We construct all goals from predefined specification templates and fix
the kernels, memory layouts, parameter ranges, input domains, and rewrite
rules before proof search.

\paragraph{Tested rules.}
We tested 54 rules on GPUs, counting each combination of rewrite,
precision, Triton operation, and operand domain as a separate rule.
Of these, 36 passed the checks for systematic bias and error amplification
and are available for use in proofs (Table~\ref{tab:empirical-rules}).
The remaining 18 were not admitted; for example, rewriting $\exp(a-b)$ as
$\exp(a)/\exp(b)$ in FP32 using \code{tl.exp} failed the bias check.

\begin{table}[t]
\centering
\caption{The 36 tested rules available to proofs, grouped by rewrite.
Rules with different precisions, Triton operations, or operand domains
count separately.}
\label{tab:empirical-rules}
\tablecaptionspace
\vspace{4pt}
\begingroup
\small
\setlength{\tabcolsep}{4pt}
\renewcommand{\arraystretch}{1.18}
\begin{tabular*}{\columnwidth}{@{\hspace{4pt}}l@{\extracolsep{\fill}}r@{\hspace{4pt}}}
\toprule
\textbf{Rewrite category} & \textbf{\# Rules} \\
\midrule
Addition and multiplication reassociation & 6 \\
Distributivity and fused multiply-add & 6 \\
Subtraction cancellation and zero elimination & 6 \\
Division and reciprocal rewrites & 6 \\
Cast removal and accumulation promotion & 4 \\
Exponential difference decomposition & 3 \\
Log-exp cancellation & 1 \\
Conditional log-product and log-exp rewrites & 4 \\
\midrule
\textbf{Total} & \textbf{36} \\
\bottomrule
\end{tabular*}
\endgroup
\end{table}

\paragraph{Environment.}
Each agent task runs in a separate E2B sandbox with eight CPU cores and
32\,GB RAM.
We perform final proof checking with Lean 4.29.0 on an AMD EPYC 9V74
server (96 logical CPUs, 380\,GiB RAM) running Ubuntu 22.04.5 LTS.
We run numerical tests on an NVIDIA H-series GPU with PyTorch 2.13.0,
Triton 3.7.1, and CUDA 13.0.

\begin{table}[t]
\centering
\caption{Results on \benchname{}.
\emph{Formalized}: tasks whose kernels pass source checks and differential
tests (RQ1).
\mbox{\emph{Settled}}: goals proved or refuted by \agentname{} with GPT-6 Astra
(RQ2).
FP denotes floating-point arithmetic.}
\label{tab:results}
\tablecaptionspace
\vspace{4pt}
\begingroup
\small
\setlength{\tabcolsep}{2.5pt}
\renewcommand{\arraystretch}{1.18}
\begin{tabular*}{\columnwidth}{@{\hspace{4pt}}l@{\extracolsep{\fill}}cclc@{\hspace{4pt}}}
\toprule
\multirow{2}{*}{\textbf{Subset}} & \multirow{2}{*}{\textbf{Tasks}}
 & \textbf{RQ1} & \multicolumn{2}{c}{\textbf{RQ2}} \\
\cmidrule(lr){3-3}\cmidrule(lr){4-5}
 & & \textbf{Formalized} & \textbf{Goal} & \textbf{Settled} \\
\midrule
\multirow{2}{*}{\subsetKernels{}} & \multirow{2}{*}{184} & \multirow{2}{*}{177}
 & Real correctness & 176 \\
 & & & FP equivalence & 174 \\
\addlinespace[4pt]
\multirow{2}{*}{\subsetBugs{}} & 35 & 31 & FP equivalence & 30 \\
 & 30 & 27 & FP refutation & 27 \\
\addlinespace[4pt]
\subsetPretrain{} & 269 & 182 & FP equivalence & 160 \\
\midrule
\textbf{Total} & \textbf{518} & \textbf{417} & & \textbf{567} \\
\bottomrule
\end{tabular*}
\endgroup
\end{table}

\subsection{RQ1: Formalization Coverage}
\label{sec:evaluation-expressiveness}

A task counts as formalized if each of its kernels passes two checks.
First, a syntactic source check confirms that the Lean body matches the
original Triton code.
Second, a differential test interprets the parsed Lean representation and
directly executes the original Triton kernel on the same inputs, memory
layouts, and data types.
We draw 3--5 test inputs per kernel from existing benchmark or
development tests.
For successful executions, we require an absolute difference below
2e-2 at every output element.
Both executions must either succeed or fail on each test.
For buggy kernels, we compare against the original Triton kernel,
with its bug preserved.

As reported in Table~\ref{tab:results}, \systemname{} successfully formalizes
417 of the 518 tasks, with coverage ranging from 67.7\% on
\subsetPretrain{} to 96.2\% on \subsetKernels{}.
Notably, all formalized kernels pass the differential test cases.
In a manual comparison of 10 randomly selected formalized kernels with
their sources, we found no discrepancies.
The formalized kernels include complex ones such as FlashAttention, whose
tiled matrix products, online softmax, causal masks, mixed-precision casts,
and block-pointer accesses are all captured.
The remaining 101 tasks are rejected during formalization with
\code{unsupported} errors.

\paragraph{Operation coverage.}
The 184 original kernels of TritonBench-G~\cite{li2025tritonbench} call 47
distinct valid \code{tl.*} operations.
The DSL supports 45 of them; the exceptions are \code{debug\_barrier}
and \code{clamp}.
Measured against Triton's language API (version 3.4), the DSL supports about
60 of roughly 100 operations other than data types.
These operation-level counts do not establish whole-kernel formalization
coverage, which additionally requires the source checks and differential
tests described above.

\subsection{RQ2: Proof Generation}
\label{sec:evaluation-capability}

We run \agentname{} with GPT-6 Astra in the Codex harness, allowing up to
eight hours per goal.
The kernel lemma library is not available during these runs.
After completing the runs, we automatically construct the library from
the proofs generated by GPT-6 Astra.
A goal counts as settled only if its proof or refutation passes the
independent proof checker.

Table~\ref{tab:results} also summarizes the results.
\agentname{} proves 176 of the 177 correctness goals over the reals
(99.4\%).
For floating-point goals, it settles 391 of 417 (93.8\%): it proves 364
equivalences and refutes all 27 formalized buggy pairs.
The success rate ranges from 87.9\% on \subsetPretrain{} to 100\% on the
buggy pairs of \subsetBugs{}.
The proved kernels include the forward pass of
FlashAttention~\cite{dao2022flashattention}: \agentname{} proves that it
computes both the attention output and the log-normalizer correctly over
the entire launch grid, for every valid shape and memory layout, and that
it is equivalent to its optimized variant modulo the rules.
Successful attempts take from 37 minutes to 7 hours and 54 minutes, with a
mean of 122.5 minutes, including Lean checking.
The 27 unfinished goals (one correctness and 26 floating-point goals) all
reached the time limit, some after partial progress.

\subsection{RQ3: Ablation of Lemmas and Tactics}
\label{sec:evaluation-efficiency}

We use the 417 formalized tasks with four configurations of LLMs
and agent harnesses: Kimi-K3.1 and DeepSeek-V4.1-Flash with Pi,
GPT-6.1-Sol with Codex, and Opus-5.5 with Claude Code.
All configurations have a two-hour limit per attempt.
For each configuration, we compare the full \agentname{} with an ablation
that disables both the kernel lemma library and the specialized tactics,
keeping everything else the same.
We withhold existing proofs of the target goals and do not share newly
generated lemmas across attempts.

\input{figures/proof-success}

In Figure~\ref{fig:proof-success}, the lemma library and specialized tactics
improve success rates for every configuration on every subset, with gains
of 3.4--31 percentage points.
Opus-5.5 achieves the highest success rate on \subsetKernels{} (63\%),
while GPT-6.1-Sol achieves the highest rates on \subsetBugs{} (91\%) and
\subsetPretrain{} (75\%).
Table~\ref{tab:proof-efficiency} shows the mean runtime and API cost per
attempt of the full \agentname{}, including failed attempts.
Kimi-K3.1 is the fastest (51.9 minutes), and DeepSeek-V4.1-Flash is the
cheapest (\$0.15 per attempt).

\begin{table}[t]
\centering
\caption{Mean runtime and API cost per attempt of the full \agentname{},
including failed attempts and timeouts.}
\label{tab:proof-efficiency}
\tablecaptionspace
\begingroup
\small
\setlength{\tabcolsep}{4pt}
\renewcommand{\arraystretch}{1.16}
\begin{tabular*}{\columnwidth}{@{}l@{\extracolsep{\fill}}rr@{}}
\toprule
\textbf{Configuration} & \textbf{Time (min)} & \textbf{Cost (USD)} \\
\midrule
Kimi-K3.1 + Pi & 51.9 & 3.45 \\
DeepSeek-V4.1-Flash + Pi & 57.8 & 0.15 \\
GPT-6.1-Sol + Codex & 103.8 & 1.81 \\
Opus-5.5 + Claude Code & 76.6 & 2.63 \\
\bottomrule
\end{tabular*}
\endgroup
\end{table}

%% file: figures/proof-success.tex
\ifdefined\twocolumnpreprint
  \begin{figure}[!t]
\else
  \begin{figure}[!ht]
\fi
  \centering
  \ifdefined\singlecolumnpreprint
  \includegraphics[width=.72\linewidth]{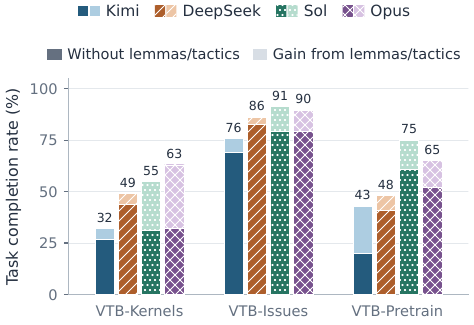}
  \else
  \includegraphics[width=\columnwidth]{figures/proof-success-plot.pdf}
  \fi
  \caption{Success rates on the formalized tasks of each subset with
four configurations of LLMs and agent harnesses and a two-hour limit. The dark segment is the rate without
the lemma library and specialized tactics; the light segment is the gain
from adding them.}
  \label{fig:proof-success}
\end{figure}

%% file: sections/07-related-work.tex
\section{Related Work}
\label{sec:related-work}

\paragraph{Verifying GPU kernels.}
GPU verification addresses concurrency safety, functional correctness,
and equivalence at different levels of representation.
GPUVerify~\cite{betts2012gpuverify} checks race freedom and barrier
divergence, while FaialAA~\cite{liew2024faialaa} analyzes data races.
These checks complement \systemname{}, which does not reason about
concurrent execution.
TensorRight~\cite{arora2025tensorright} verifies tensor graph rewrites.

At the level of compiled code, VOLTA~\cite{driscoll2026volta} and
Racer~\cite{vu2026racer} check equivalence through symbolic execution of
PTX under exact arithmetic.
A Lean formalization of PTX memory semantics~\cite{koska2026ptxlean}
supports kernel correctness proofs, while Trident~\cite{trident2026} gives
Triton IR an executable semantics in Lean.
Gimlet~\cite{taneja2026gimlet} extracts tensor algebra from Triton IR for
bounded equivalence checking against PyTorch references.
\code{lean\_kernel\_verify}~\cite{meta2026leankernelverify} checks safety
properties of Triton and CuTe kernels through compiler IR for concrete
configurations.
At the source level, Kuiper~\cite{martinez2026kuiper} supports verified
GPU programming in F$^\star$/Pulse, cLean~\cite{ahuja2025clean} embeds a
CUDA-style DSL in Lean, and ProofWright~\cite{chatterjee2026proofwright}
combines VerCors and Rocq to verify a class of element-wise CUDA kernels.
LARK~\cite{zhang2026lark} and a framework combining Lean and
VerCors~\cite{browne2026gpuverification} verify kernels against PyTorch
references.

\systemname{} targets existing Triton kernels by preserving their source
bodies in Lean and validating source correspondence.
It combines this representation with correctness and equivalence
specifications, explicit floating-point rewrite rules, and automated proof
generation.

\paragraph{Floating-point reasoning.}
Floating-point verification offers different guarantees about numerical
behavior.
VOLTA reasons over the reals, and LARK proves equivalence under exact
arithmetic while checking floating-point behavior through GPU tests.
Static verification can establish bitwise equivalence of compiled GPU
kernels~\cite{yang2026bitwise}, while LifeJacket~\cite{notzli2016lifejacket}
verifies precise floating-point optimizations in LLVM.
The Lean and VerCors framework~\cite{browne2026gpuverification} verifies
Float32 computations in Lean with opaque transcendental functions.
Requiring exact floating-point equality restricts reorderings that change
rounding.
RESOLVE~\cite{gargary2026resolve} instead uses bitwise tests to connect
original kernels to reduced versions and Kuiper implementations, then
proves that the Kuiper implementations satisfy a common algebraic
specification.

Daisy~\cite{darulova2018daisy} and
FPTaylor~\cite{solovyev2018fptaylor} compute sound roundoff-error bounds.
Daisy's analysis has also been combined with the accuracy-improving
rewrites of Herbie~\cite{becker2018combining,panchekha2015herbie}.
RealCake~\cite{becker2022realcake} combines a flexible floating-point
semantics with accuracy analysis to verify fast-math-style optimizations
in CakeML.
These approaches quantify numerical error.
\systemname{} proves kernel equivalence modulo explicit rewrite rules,
allowing optimizations that change rounding.
Exact rules are proved in Lean; approximate rules are admitted only after
statistical tests and remain explicit assumptions of each theorem that
uses them.

\paragraph{LLMs for theorem proving and verification.}
LLM-based systems can construct machine-checked proofs through
interaction with a verifier~\cite{yang2023leandojo,song2025leancopilot,ospanov2025apollo,li2026goedelcodeprover,yang2025autoverus,tu2026autorocq,kan2026aria,ye2026aqueduct}.
Turning successful proofs into reusable knowledge requires identifying
intermediate results and generalizing them beyond the original
task~\cite{zhang2026dreamprover}.
LEGO-Prover~\cite{wang2024legoprover} and
LemmaNet~\cite{zhao2026lemmanet} explore helper-lemma discovery, while
VeriBase~\cite{zhang2026veribase} constructs reusable libraries by
generalizing code together with its theorems and proofs.

Triton kernel proofs offer recurring opportunities for such reuse:
different kernels require similar reasoning about loops, memory layouts,
and floating-point transformations.
\agentname{} captures these recurring proof steps in a lemma library and
specialized tactics, enabling general coding-agent harnesses to reuse
established results across kernel verification tasks.

%% file: sections/08-future-work.tex
\section{Limitations and Future Work}
\label{sec:future-work}

\paragraph{Trust boundary.}
Lean guarantees that each proof is correct with respect to the formalized
kernel and the theorem's assumptions.
Source checks and differential tests provide evidence, but not a proof,
that the formalization matches the Triton code.
Moreover, applying a theorem to actual GPU execution requires the Triton
compiler, runtime, and hardware to preserve the behavior defined by the
Lean semantics.
Verified lowering from Triton to GPU instructions would reduce reliance
on the Triton compiler.

\paragraph{Semantic scope.}
\systemname{} reasons about program instances individually.
Merging their results into one final memory does not establish
equivalence to concurrent GPU execution: the semantics does not cover
concurrent execution within or across program instances, including races
and barriers.
Its support for atomics is limited to a few simple cases.
It also does not model shared memory, asynchronous copies, or fixed-width
integer overflow.
Bitwise operations are restricted to nonnegative integers, and
\code{associative\_scan} supports only built-in combine functions.
Kernels whose correctness depends on these features are therefore outside
the scope of our theorems.
Future directions include extending the semantics to concurrent execution
and supporting other tile-based languages such as TileLang.

\paragraph{Numerical guarantees.}
Our tests provide statistical evidence for individual approximate rules
under one input distribution.
This evidence does not establish a numerical error bound for kernels that
combine these rules.
Moreover, our exact rules currently cover FP32 arithmetic only.
Future work could establish error bounds for individual rewrites and track
their propagation through loops and reductions, or formalize the
semantics of other numeric formats and use them directly in Lean proofs.

\paragraph{Proof cost.}
Proof generation remains costly because proofs are often much longer than
the kernels they verify, and LLM agents still struggle to construct them
efficiently.
Repeated rounds of reasoning, proof revision, and Lean feedback increase
both runtime and API cost.
Training specialized models on kernel proofs could make invariant
construction and lemma selection more efficient.
Better agent harnesses could improve context management and the use of
Lean feedback, reducing redundant reasoning and unnecessary tool calls.

%% file: sections/09-conclusion.tex
\section{Conclusion}
\label{sec:conclusion}

We have introduced \systemname{}, a framework for verifying Triton kernels
in Lean.
\systemname{} preserves Triton source bodies in Lean and validates their
correspondence with the original code.
Its specifications cover real-arithmetic correctness and memory safety
over declared input domains.
It handles floating-point arithmetic by proving equivalence modulo
explicit rewrite rules.
Tested rules remain explicit assumptions, recording the numerical
conditions of each guarantee.
\agentname{} combines LLM agents with reusable kernel lemmas and
specialized tactics to automate proof construction.
An independent checker validates each proof against the original
specification.

On \benchname{}, \systemname{} formalizes 81\% of the tasks and settles
94\% of the resulting floating-point goals.
Across the evaluated models and agent harnesses, the lemma library and
tactics consistently improve proof success rates.
Together, source-level reasoning and proof reuse can bring machine-checked
guarantees into kernel development.

%% file: sections/11-flash-attention-example.tex
\par
\ifdefined\singlecolumnpreprint\else
\noindent\begin{minipage}{\columnwidth}
\fi
\backmattersection{FlashAttention Proof Example}

Attention computes a weighted sum of value vectors $v_j$ for a query
vector $q$ and key vectors $k_j$.
Let $t_j$ be the scaled dot product between $q$ and $k_j$.
The output is
\begin{equation}
\label{eq:flash-attention}
  y(q)=\frac{\sum_{j\in\mathcal J}e^{t_j}v_j}
                 {\sum_{j\in\mathcal J}e^{t_j}}.
\end{equation}
Here $\mathcal J$ contains the keys visible to the query.
FlashAttention~\cite{dao2022flashattention} processes the keys in blocks
without storing the full score matrix in GPU memory.
For each output coordinate, it maintains $(M,\ell,a)$: the maximum score,
normalization factor, and weighted sum.

\lstdefinestyle{flashproof}{
  style=leankernel,
  style=proofcolors,
  basicstyle=\proofcodefont,
  frame=l,
  framesep=4pt,
  framexleftmargin=0pt,
  xleftmargin=6pt,
  xrightmargin=4pt,
  aboveskip=6pt,
  belowskip=6pt,
  language={},
  keywords={theorem,specification,by,let,have,obtain,simpa,only,using,exact,rw,fun,simp,rfl},
  keywords=[2]{},
  literate={ℝ}{{$\mathbb{R}$}}1
           {×}{{$\times$}}1
           {⊔}{{$\sqcup$}}1
           {←}{{$\leftarrow$}}1
           {⟨}{{$\langle$}}1
           {⟩}{{$\rangle$}}1
           {≠}{{$\ne$}}1
           {⊥}{{$\bot$}}1
           {→}{{$\to$}}1
           {⊨}{{$\models$}}1
}

\paragraph{Block update.}
For the next nonempty key block $B$, the kernel updates the state as
\begin{equation}
\label{eq:flash-block-update}
\begin{aligned}
  M'&=\max\bigl(M,\max_{j\in B}t_j\bigr),
      \quad \alpha=e^{M-M'},\\
  \ell'&=\alpha\ell+\sum_{j\in B}e^{t_j-M'},\\
  a'&=\alpha a+\sum_{j\in B}e^{t_j-M'}v_j.
\end{aligned}
\end{equation}
Both sums are rescaled to the new maximum before adding the block's
contribution.
To use \code{exp2}, the implementation rescales scores according to
$e^t=2^{t/\ln 2}$.
The code uses rescaled scores $s_j$ and maximum $m$, with
\code{pow2 x} denoting $2^x$.

\ifdefined\singlecolumnpreprint
\noindent\begin{minipage}{\columnwidth}
\fi
For processed score--value pairs \code{xs}, let $D=\sum_j2^{s_j}$ and
$N=\sum_j2^{s_j}v_j$, named \code{denominator} and \code{numerator}.
The invariant \code{anchored} states $\ell=2^{-m}D$ and $a=2^{-m}N$
for a nonempty prefix.
The block-update lemma preserves this invariant.
The fields \code{st.2.1} and \code{st.2.2} select $\ell$ and $a$;
$\sqcup$ is maximum, and $\bot$ is the initial maximum for the empty
prefix, handled by \code{hz}.

\begin{lstlisting}[style=flashproof]
theorem running_append_block
    (xs block : List (ℝ × ℝ)) :
    let st := running xs
    let next := maximum xs ⊔ maximum block
    (next,
      st.2.1 * (WithBot.realExp2
        (WithBot.realSub (maximum xs) next)).unbotD 0 +
        (block.map (fun v =>
          pow2 (v.1 - next.unbotD 0))).sum,
      st.2.2 * (WithBot.realExp2
        (WithBot.realSub (maximum xs) next)).unbotD 0 +
        (block.map (fun v =>
          pow2 (v.1 - next.unbotD 0) * v.2)).sum) =
      running (xs ++ block) := by
  obtain ⟨hd, ha⟩ := anchored xs
  have hz : maximum xs = ⊥ → xs = [] :=
    maximum_eq_bot_imp_nil xs
  have h := osStepBot_block_eq (maximum xs)
    (running xs).2.1 (running xs).2.2
    (numerator xs) (denominator xs) block hd ha
    (fun h => by simp [hz h, denominator])
    (fun h => by simp [hz h, numerator])
  simpa only [running, List.foldl_append,
    ← running_max xs] using h
\end{lstlisting}
\end{minipage}

\noindent\begin{minipage}{\columnwidth}
For each output coordinate, the kernel loop maintains that its
accumulation state matches \code{running xs} for the keys processed so far.
The block-update lemma preserves this relation when the next block is
processed.

\paragraph{Normalization.}
A nonempty prefix has a finite maximum $r$.
The second proof substitutes the invariant into $a/\ell$ and cancels the
common positive factor $2^{-r}$, giving the reference result $N/D$.
The kernel proof combines this result and the corresponding log-sum-exp
identity with execution and memory lemmas.

\begin{lstlisting}[style=flashproof]
theorem ratio_eq_reference
    (xs : List (ℝ × ℝ)) (hne : xs ≠ []) :
    (running xs).2.2 / (running xs).2.1 =
      numerator xs / denominator xs := by
  obtain ⟨r, hr⟩ := maximum_finite xs hne
  rw [(anchored xs).1, (anchored xs).2, hr]
  exact mul_div_mul_left _ _
    (ne_of_gt (pow2_pos (-r)))
\end{lstlisting}
\end{minipage}

\noindent\begin{minipage}{\columnwidth}
\paragraph{Kernel correctness.}
At the kernel level, \code{attentionIO} describes the complete launch and
its memory layout; \code{attentionFormula} specifies the attention values
and the base-2 logarithm of the softmax denominator.
The specification retains the source's approximation of $1/\ln 2$.
The hypotheses \code{hs} and \code{ho} require a valid shape and distinct
addresses for distinct output elements.
On real inputs, \code{whole\_real} guarantees memory safety, successful
execution, the specified outputs, and unchanged memory outside the
declared write regions.
The proof below instantiates an auxiliary theorem with the score, weight,
and output functions.
The three \code{rfl} arguments confirm that these functions match the
required definitions.
Supporting definitions and auxiliary proofs are not expanded.

\begin{lstlisting}[style=flashproof]
specification whole_real (x : Layout)
    (hs : x.shape.Valid) (ho : OutputInjective x)
    (scale : ℝ) :
    Spec.Real ((attentionIO x scale)
      ⊨{LogicalIO.RealInputs x}
        (attentionFormula x scale)) :=
  ReaderConnections.whole_real x hs ho scale
    (attentionScore x scale) (attentionWeight x scale)
    (attentionFormula x scale) rfl rfl rfl
\end{lstlisting}
\end{minipage}
\ifdefined\publicationversion\par\fi

%% file: sections/10-ai-assisted-development.tex
\backmattersection{AI Assistance}

We used Claude Code and GPT-6 Astra to assist with the development of
\systemname{}.
The authors were primarily responsible for framework design, specification
development, code review, and validation of the reported results.
Kernel translations underwent structural source checks and differential
tests; accepted proofs passed the independent proof checker.

For manuscript preparation, we used GPT-6.1-Sol and Opus-5.5 to
polish the prose and figures.
The authors are responsible for the manuscript's technical claims and the
final text and figures.